\documentclass{article}

\usepackage[preprint]{neurips_2026}

\usepackage[utf8]{inputenc} 
\usepackage[T1]{fontenc}    
\usepackage{hyperref}       
\usepackage{url}            
\usepackage{booktabs}       
\usepackage{amsfonts}       
\usepackage{nicefrac}       
\usepackage{microtype}      
\usepackage{xcolor}         
\usepackage{graphicx}
\usepackage{amsmath}

\title{Scholarly Communication Should Employ World Models to Make Implicit Knowledge Explicit}

\author{%
  Azanzi Jiomekong\thanks{Part of this work was conducted during the secondment carried out within the framework of the THIRDWAVE EU project (Grant Agreement No. 101236394).} \\
  Department of Computer Science, University of Yaounde I \\
  Yaounde, Cameroon  \\
  and     \\
  TIB Leibniz Information Centre for Science and Technology \\
  Hannover, Germany   \\
  \texttt{jiomekong@tib.eu} \\
  \And
  Sören Auer \\
  TIB Leibniz Information Centre for Science and Technology \\
  Hannover, Germany   \\
}

\begin{document}

\maketitle

\begin{abstract}
This position paper argues that \textbf{``scholarly communication should transition from static PDFs to Scientific World Models (SWMs).''} Actually, recent advances in foundation models have significantly improved the ability of machine learning (ML) systems to process and generate scientific text, enabling new paradigms in artificial intelligence (AI) for science, literature understanding, and retrieval-augmented reasoning. In parallel, knowledge graphs (KGs) and ontologies reflect a growing demand for structured and machine-interpretable representations of scientific knowledge. However, current approaches still treat scientific literature primarily as static PDFs or embeddings, thereby failing to represent its underlying epistemic structure-namely, scientific claims, causal dependencies, uncertainty, and provenance. We argue that this limitation is fundamental: scientific knowledge is not a collection of independent documents, but a dynamically evolving system of interacting claims and evidence that should be modeled as a world model (WM). To address this, we propose that scholarly communication should transition from static PDF artifacts to Scientific World Models (SWMs), structured as modular neuro-symbolic (NeSy) systems operating through three layers: a perception layer for knowledge extraction, a working memory layer that provides a transient reasoning space, and a long-term memory layer that organizes this information into a persistent, machine-readable, structured representation. We argue that SWMs provide a unified substrate for key scientific tasks, including automated literature reasoning, structured peer review, claim verification, hypothesis generation, and plagiarism detection. By bridging latent predictive modeling and explicit epistemic structures, SWMs offer a foundation for transforming scientific communication into a machine-interpretable, dynamically updatable knowledge system.
\end{abstract}


\section{Introduction}
This position paper argues that: \textbf{``scholarly communication should transition from static PDFs to Scientific World Models (SWMs).''} 

A World Model (WM) is an internal representation of the environment that supports prediction, simulation, and planning by capturing the structure and dynamics of the world~\cite{ha2018WM, LeworldmodelsLecun2026WM}. World models have become an active area of ML research~\cite{ha2018WM, LeworldmodelsLecun2026WM, zhang2025WM, sun2026latentWM, bi2025LAWM, auer2026knowledgegraphsGWM, garrido2026LAWM, poudel2023langGWM, Stefano2025NeSyGWM}. WMs can be broadly classified along several dimensions, most notably into Latent (implicit) WMs~\cite{LeworldmodelsLecun2026WM, sun2026latentWM, bi2025LAWM, garrido2026LAWM} and Grounded (explicit) WMs~\cite{auer2026knowledgegraphsGWM, poudel2023langGWM, Stefano2025NeSyGWM}. Latent knowledge refers to knowledge that is encoded within a model's internal representations but is not explicitly represented in a symbolic or interpretable form. Rather than being stored as discrete facts, it is distributed across parameters and embedded in high-dimensional vector spaces. Grounded knowledge refers to knowledge represented in an explicit, structured, and interpretable form, typically as symbolic objects, so that it can be directly queried, verified, and traced to supporting evidence. Accordingly, latent WMs encode knowledge in distributed, continuous representations (e.g., neural activations or embeddings) learned from data~\cite{LeworldmodelsLecun2026WM, sun2026latentWM, bi2025LAWM, garrido2026LAWM}. They enable flexible pattern recognition, generalization, and probabilistic inference. However, they lack explicit structure for direct interpretation, verification, or provenance tracking. Grounded WMs represent knowledge in explicit, structured forms (e.g., ontologies and knowledge graphs (KGs)), where entities, relations, and constraints are directly accessible, supporting interpretability, consistency checking, and traceable reasoning~\cite{auer2026knowledgegraphsGWM, poudel2023langGWM, Stefano2025NeSyGWM}. However, they often struggle with ambiguity, incompleteness, and scalability in highly dynamic domains.

In current practice, these paradigms remain siloed: grounded WMs are developed in knowledge extraction and semantic indexing research~\cite{auer2020improving, auer2025ORKGNesy, jiomekongORKG2024, Stefano2025NeSyGWM, auer2026knowledgegraphsGWM, WangMicrosoftGraph2020, Wade2022TheSemanticScholar, DessiCS-KG2022, priem2022openalex, SpringerSciGraph2024, jiomekongLinkedOpenLitReview2024}, while latent WMs are driven by LLM-based scientific assistants and retrieval pipelines~\cite{pornprasit2022enhancing, lu2024aiScience, gottweis2025towards, whitfield2023elicit, gardner2018allennlp, eger2025transformingsciencelargelanguage, SorenTIBAssistant2025}. The absence of bidirectional unification between these representations results in epistemic fragility: systems are unable to jointly ground, reason about, and update scientific knowledge consistently, leading to models that cannot reliably explain their reasoning, verify claims against structured evidence, or simulate counterfactuals in a scientifically meaningful way.

On the other hand, KGs are difficult to construct manually, as they require extensive expert effort for schema design, entity and relation specification, and large-scale curation of structured scientific knowledge~\cite{kroetsch2016special, jiomekongORKG2024, jiomekong2019extracting}. Automatic construction approaches (e.g., those based on LLMs) partially alleviate this burden but remain unreliable due to hallucinations, weak grounding in formal schemas, inconsistent extraction of relations, and limited guarantees of completeness, correctness, and provenance tracking~\cite{ALANSARI2026100970, banerjee2024llms}. This is further hindered by the rapid growth of scientific literature, which introduces continuous updates, heterogeneous reporting styles, and an ever-expanding space of entities and claims that are difficult to normalize and maintain at scale.

Building on this distinction between latent and grounded representations, we argue that a comprehensive WM of science must explicitly integrate both forms of knowledge within a unified framework. In this view, scientific knowledge cannot be reduced to either distributed neural representations or static symbolic structures alone, but should instead be understood as a continuously evolving system in which both implicit regularities and explicit facts co-evolve. In particular, we interpret the scientific process itself as a dynamic world modeling problem: the environment corresponds to the evolving body of scientific knowledge; research artifacts such as papers, datasets, and experimental reports constitute partial and noisy observations of this environment; and scientific methods define transformation rules that govern transitions between epistemic states.

The rapid growth of scientific publications has created a scalability crisis: researchers today face information overload~\cite{jiomekongLinkedOpenLitReview2024, auer2026knowledgegraphsGWM, jiomekongAI4SC2025, AuerSecondAI4SC2026}, which may lead to spending disproportionate time searching for related work, extracting scientific insights, and reconstructing the implicit logic of discovery from narrative text. Scientific papers, historically the atomic unit of knowledge~\cite{auer2020improving, auer2026knowledgegraphsGWM}, were designed for human consumption (PDF, prose, figures), not for rigorous, machine-mediated reasoning. Scientific communication today suffers from lossy compression: researchers internalize high-dimensional WMs of their domains and encode them into narratives optimized (limited by venue page limits) for human readability. Compressing the full scientific process from hypothesis formulation to experimental design, data processing, and result interpretation into PDFs and static tables and figures inevitably loses critical information such as intermediate reasoning steps, negative results, iterative experimental decisions, and implicit modeling assumptions made throughout the research process. The result is an epistemic gap between the author's internal model and the external representation. This gap is especially problematic in ML, where benchmark-centric evaluation and rapid publication incentivize surface-level reporting over formal knowledge structure. Modern machine learning (ML) systems, including large language models (LLMs), struggle to reconstruct underlying causal mechanisms because those structures were never explicitly encoded. Therefore, they are prone to hallucination, generating plausible but unverifiable claims because they optimize next-token probability rather than structured reasoning. This limitation is increasingly evident in scientific domains, where citation hallucination and incorrect claim attributions have been documented~\cite{ChatGPTHallucinatesBuchanan2024, HallucinationSysReviewChelli2024}.

We argue in this paper that scientific contributions should be formalized not as static documents, but as state updates to a shared scientific world model, inducing structured transformations over both latent representations and grounded memory. In this view, each paper is a modular transformation that updates a persistent, structured state of scientific knowledge by adding explicit claims, assumptions, evidence, and dependencies. This reframing enables machine-assisted reasoning that is traceable, verifiable, and scalable. To conceptualize the integration of latent and grounded representation, we draw inspiration from layered models of human cognition, which suggest that reliable reasoning emerges from the interplay between flexible internal representations and structured, persistent memory. Analogously, we posit that robust scientific reasoning requires both the expressive power of neural representations and the rigor of explicit symbolic structure. We therefore distinguish three functional layers: \textit{(1) Perception/Encoding layer}, which extracts structured scientific content from scholarly artifact; \textit{(2) Working memory layer}, a transient reasoning module that performs controlled inference and content generation over retrieved knowledge; \textit{(3) Long-Term memory layer}, which stores persistent and auditable scientific knowledge in structured graphs governed by ontological constraints.

\section{We need a World Model for Science}
This section establishes the conceptual foundation for SWMs by motivating the need for bidirectional integration between latent and grounded representations of scholarly knowledge. Building on this principle, we derived a formal mathematical formulation that captures the layered structure, dynamics, and interaction mechanisms of SWMs. Details on the guiding principles are provided in Appendix~\ref{Appendix:SWMsGuidingPrinciples}, and applications of SWMs are presented in Appendix~\ref{Appendix:SWMsApplications}

\subsection{The vision}
The aspiration to build WMs that robustly support scientific reasoning requires moving beyond paradigms that treat latent and grounded representations as independent solutions. In real-world scientific workflows, these two forms of knowledge are deeply intertwined: researchers reason through implicit semantic abstractions (e.g., analogies, intuitions, patterns across papers) while simultaneously relying on explicit structures (e.g., definitions, experimental protocols, causal assumptions, and citations) to justify and validate claims. Crucially, scientific progress is itself a recursive update process: latent reasoning procedures candidate hypotheses and interpretations, which are then consolidated into explicit scientific claims through publication, peer review, and validation. This feedback loop suggests that scalable scientific world modeling requires bidirectional coupling, in which neural models support extraction and generalization, while symbolic structures enforce explicitness, traceability, and epistemic constraints. A SWM should support the following fundamental capabilities:
\begin{itemize}
    \item \textit{Representation:} encodes the current state of scientific knowledge as a structured, queryable, and updatable object. For example, a food composition SWM explicitly represents a claim such as \emph{``koki increases vitamin A intake''} as a typed graph fragment linking \texttt{Food}, \texttt{Nutrient/Food composition}, with provenance pointing to the source paper.
    
    \item \textit{Dynamics (knowledge update):} represents how scientific knowledge evolves through new publications, corrections, contradictions, and refinements. For example, if a new paper reports that \emph{``koki contains significantly lower vitamin A under preparation protocol than previously reported under another preparation protocol''}, the SWM updates the corresponding nutrient-value node, adds a new measurement context, and records the contradiction as an explicit edge between competing claims rather than overwriting prior evidence.

    \item \textit{Reasoning and simulation:} Support structured querying, hypothesis testing, contradiction detection, and counterfactual reasoning. For example, the SWM can answer a query such as \emph{``If a vitamin A-deficient child consumes a diet including koki (100g/day), prepared under a determined protocol, what is the predicted vitamin A intake range, and how does it compare to recommended dietary allowances?''}) by combining nutrient composition evidence, portion-size normalization, and uncertainty metadata.
    
    \item \textit{Scientific forensics and hallucination detection:} Beyond reasoning and generation, SWMs support epistemic auditing by enabling forensic analysis of scientific content. For example, if an LLM-generated paragraph claims that \emph{``Ponka et al.~\cite{ponka2016CamFoodnutrient} reports that koki contains 1200 $\mu g$ retinol equivalents per 100g''}, the SWM can automatically check whether such a claim is supported by any provenance-linked evidence in the KG. If no matching source is found, the statement is flagged as unsupported (hallucinated) or inconsistent with existing measurements; similarly, suspicious citation patterns or duplicated claim structures across manuscripts can be detected as potential plagiarism or citation manipulation.
\end{itemize}

\begin{figure}
    \centering
    \includegraphics[scale=0.34]{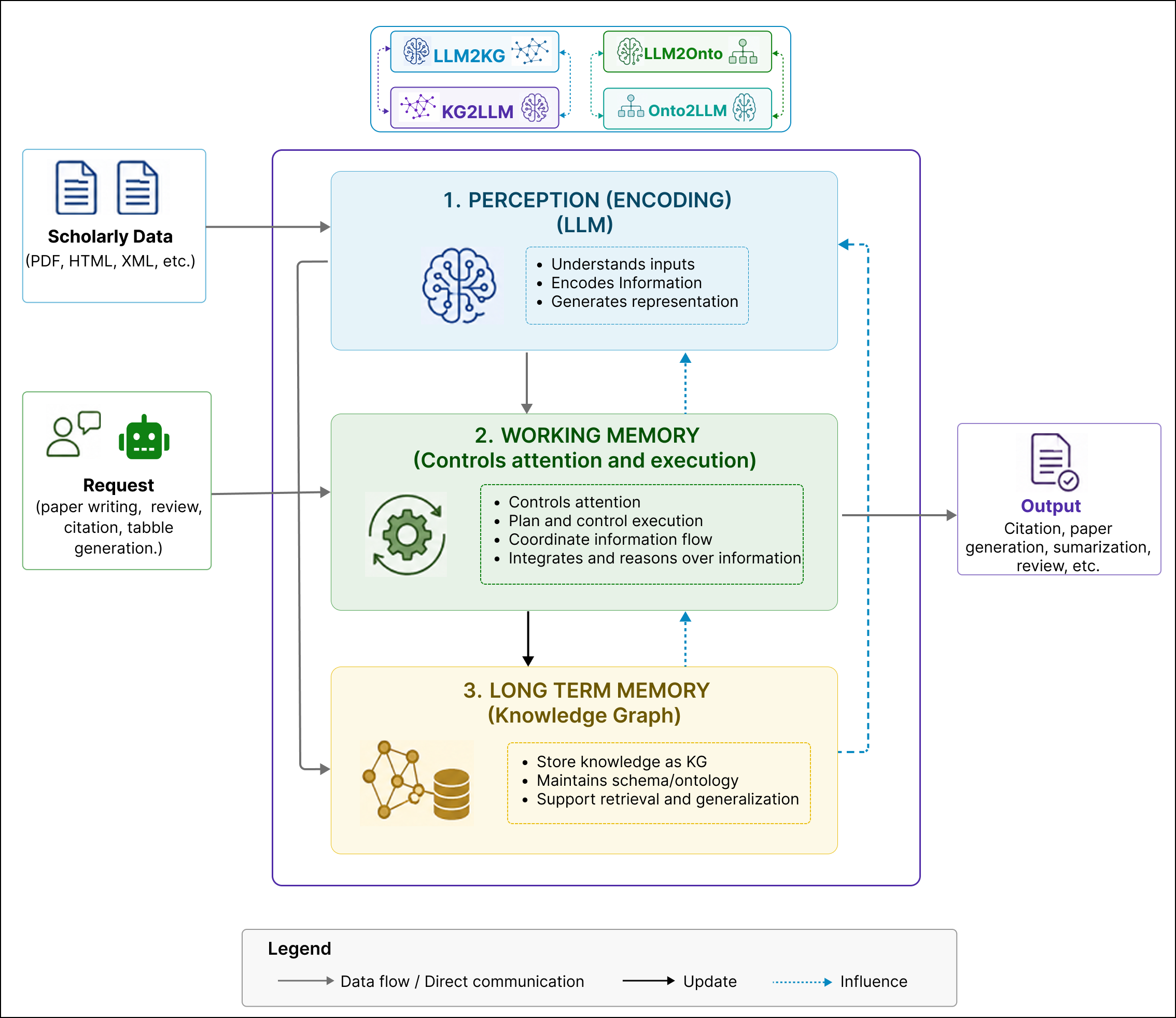}
    \caption{The layered world model of science}
    \label{fig:SWMArchitecture}
\end{figure}

Inspired by layered abstractions commonly used in cognitive science, particularly the distinction between perception, working memory, and long-term memory~\cite{taylor2015global, patterson2014human}, we organize SWMs into three interacting layers in which LLMs support extraction, flexible inference, and generations, while KGs provide durable structure, verification, and traceability. We formulate SWMs as a closed-loop neuro-symbolic architecture~\cite{auer2025ORKGNesy, saxena2026neurosymbolic} illustrated by Fig.~\ref{fig:SWMArchitecture}: perception proposes structured candidates, validation inserts them into grounded memory, and working memory uses retrieved grounded evidence for reasoning and generation. This bidirectional coupling between latent reasoning and grounded memory is the central architectural mechanism enabling SWMs to move beyond document-centric processing toward epistemically structured scientific reasoning in which scientific papers are no longer static narrative artifacts, but modular epistemic updates to a shared machine-actionable model of scientific knowledge. In Fig.~\ref{fig:SWMArchitecture}, the latent state evolution (governed by neural inference generation) and the grounded evolution (driven by structured extraction and graph updates) are coupled through bidirectional interfaces.

\textit{Layer 1: Perception / Encoding (LLM-guided extraction).} Transforms scholarly artifacts (PDF, tables, figures, code, supplementary materials) into structured candidate knowledge, including structured representations of: (i) scientific entities such as tasks, datasets, methods, metrics; (ii) comparative statements (e.g., ``improves over''); experimental settings and assumptions, and evidence links. To this end, it performs multimodal scientific parsing, including document segmentation, citation and reference resolution, table and figure interpretation, and metadata extraction and normalization into structured, machine-readable forms. It leverages the following interfaces:
\begin{itemize}
    \item LLM2KG: Ontology-guided KG population. The first key interface, LLM2KG, converts extracted candidates into grounded graph updates. Extraction is constrained by the ontology to reduce ambiguity and enforce schema consistency. This yields accepted assertions that are inserted into the KG together with provenance.
    \item LLM2Onto: Ontology extension and schema evolution. Scientific domains evolve rapidly: new tasks, benchmarks, and evaluation practices emerge continuously. The second interface, LLM2Onto, proposes ontology enrichment by identifying novel entity types, relations, or hierarchical refinements not yet captured in the ontology. Candidate schema updates are subject to human or automated validation before being incorporated, ensuring the controlled evolution of the epistemic contract.
\end{itemize}

\textit{Layer 2: Working Memory (LLM-based reasoning workspace).} The working memory layer is instantiated by an LLM acting as a transient reasoning workspace. It performs controlled reasoning, synthesis, and task execution using retrieved knowledge, supporting AI-for-Science tasks such as literature comparison, hypothesis generation, review assistance, scientific writing, checking hallucinated content, plagiarism detection, novelty checking, and claim consistency analysis. To this end, it leverages the following interfaces:
\begin{itemize}
    \item \textit{KG2LLM:} Grounded Retrieval for Evidence-Based generation. The third interface, KG2LLM, retrieves and integrates structured knowledge from the knowledge graph into the LLM reasoning context to condition generation on explicit, provenance-aware evidence. This mechanism can be viewed as a semantically grounded extension of retrieval-augmented generation (RAG)~\cite{BarnettRAGFailure2024, gao2023retrieval} and knowledge-augmented generation (KAG)~\cite{saxena2026neurosymbolic} approaches, where retrieved symbolic structures directly constrain and guide the generation process rather than serving as unstructured context augmentation. Instead of retrieving unstructured text chunks, the system retrieves typed claims, provenance-aware evidence, and normalized entities, enabling traceable scientific outputs and reducing hallucinations.
    \item \textit{Onto2LLM:} Epistemic Guardrails and Schema-Constrained Generation: The fourth interface, Onto2LLM, constraints extraction and generation by enforcing the ontology and constraint set. It ensures that generated outputs conform to admissible claim types and scientific terminology, and that extracted assertions satisfy schema-level validity.
\end{itemize}

\textit{Layer 3: Long-Term Memory (Grounded scientific state).} The long-term memory layer stores the persistent state of scientific knowledge as a grounded scholarly KG. It provides machine-readable representations of scientific entities, claims, evidence, and provenance.

\subsection{Mathematical Formulation of a Scientific World Model}
We formalize the SWM as a partially observable, latent predictive WM of science, where scientific knowledge evolves through a structured transition process over latent epistemic states.

\textit{Scientific Environment and State.}
Let $\mathcal{A}$ denote the space of scholarly artifacts, including papers, supplementary material, datasets, and code repositories. At time $t$, the scientific community produces an artifact $a_t \in \mathcal{A}$, which induces an epistemic update of the global scientific state. In this paper, we define the scientific world state by the equation~\ref{Eq:SWMs} in which $G_t$ is the grounded long-term memory represented as a structured scholarly knowledge graph; $Z_t$ is the latent working-memory state (neural state representation); $O$ is an ontology defining admissible entity types and relation schemas; $C$ is a set of epistemic constraints (e.g., logical rules, SHACL shapes).
\begin{equation}\label{Eq:SWMs}
    S_t = (G_t, Z_t, O, C),
\end{equation}

Therefore, scientific progress is modeled as a state transition by the equation~\ref{Eq:ScientificProgress}, in which $\mathcal{T}$ is a world model transition operator induced by the publication and assimilation of $a_t$.
\begin{equation}\label{Eq:ScientificProgress}
    S_{t+1} = \mathcal{T}(S_t, a_t),
\end{equation}

\textit{Long-Term Memory as a Grounded Scholarly Graph}
The long-term memory is modeled as a knowledge graph by equation~\ref{Eq:LongTermMem} in which $V \subseteq Con$ is a set of node identifiers; $E \subseteq Con$ is a set of edge identifiers; $SG \subseteq 2^{V \times E \times V}$ is a set of subgraph identifiers; $L \subseteq Con$ is a set of labels; $P \subseteq Con$ is a set of properties; $U \subseteq Con$ is a set of values (literals or resources); $e : E \rightarrow (V \cup SG)\times (V \cup SG)$ maps each edge to a pair of nodes or graphlets; $l : V \cup E \cup SG \rightarrow 2^L$ assigns labels to nodes, edges, and graphlets; $p : V \cup E \cup SG \rightarrow 2^{P \times U}$ assigns property-value pairs to nodes, edges, and graphlets. This grounded structure explicitly stores scientific objects such as \texttt{Paper}, \texttt{Claim}, \texttt{Dataset}, \texttt{Method}, \texttt{Metric}, and \texttt{Result}, as well as relations such as \texttt{evaluatedOn}, \texttt{improvesOver}, \texttt{usesDataset}, and \texttt{contradicts}.

\begin{equation}\label{Eq:LongTermMem}
G_t = (V,E,SG,L,P,U,e,l,p),
\end{equation}

\textit{Latent Working Memory}
The working memory is a latent neural state $Z_t \in \mathbb{R}^d$ computed by an LLM-based controller. Let $\mathcal{Q}$ be the space of tasks or queries (e.g., summarization, review generation, hypothesis proposal). The working memory state is updated by conditioning on retrieved grounded knowledge and the current artifact (see~\ref{Eq:latentMem}). In this equation, $f_{\theta}$ is a neural function (e.g., transformer) and ${Retrieve}$ is a retrieval operator that selects relevant graphlets from $G_t$.
\begin{equation}\label{Eq:latentMem}
    Z_{t+1} = f_{\theta}(Z_t, a_t, {Retrieve}(G_t, a_t)),
\end{equation}

To bridge symbolic and latent representations, we define an embedding function: $\phi_t : (V \cup E \cup SG) \rightarrow \mathbb{R}^d$ which maps nodes, edges, and graphlets into a continuous vector space. The embedding $\phi_t$ is learned either jointly with the LLM controller or via predictive representation-learning objectives.

\textit{Perception Layer: Scholarly Encoding and Extraction}
The perception layer maps raw scholarly artifacts into candidate structured assertions.
Let $a_t$ denote a scholarly artifact (PDF, LaTeX, HTML, tables, code), $\mathcal{H}$ is a hypothesis space of candidate scientific assertions $h$ and $t$ are entities (head and tail), $r$ is a relation type, $\alpha \in [0,1]$ is a confidence score, and $\epsilon$ is an evidence pointer (e.g., text span, table cell, figure region). The perception operator $\Pi_{\psi}$ is defined by the equation~\ref{Eq:perception} and the list of candidates the neural perception model proposes is presented by the equation~\ref{Eq:perceptionCandidates}. 
\begin{equation}\label{Eq:perception}
    \Pi_{\psi} = \mathcal{A} \rightarrow \mathcal{H},
\end{equation}

\begin{equation}\label{Eq:perceptionCandidates}
    \hat{T}(a_t) = \{(h,r,t,\alpha,\epsilon)\},
\end{equation}

Once extracted, symbolic validation is performed, and ontology-constrained updates are applied to partition candidates into accepted, rejected, and uncertain assertions. Let $O$ denotes the ontology and $C$ a set of constraints (e.g., SHACL shapes, logical rules, typing restrictions), $T_t^{+} = {Validate}(\hat{T}(a_t), O, C)$ the set of accepted facts; $T_t^{-} = \hat{T}(a_t) \setminus T_t^{+}$ the set of rejected facts and $T_t^{?} = {NeedsReview}(\hat{T}(a_t), O, C)$, the set of facts that need reviews. A validation operator enforcing admissibility is presented by equation~\ref{Eq:latentMem} and the KG update is presented by~\ref{Eq:KGUpdate} in which $\oplus$ is a monotonic update (graph insertion or revision with provenance).
\begin{equation}\label{Eq:latentMem}
    \text{Validate}: \mathcal{H} \times O \times C \rightarrow (\mathcal{T}^{+},\mathcal{T}^{-},\mathcal{T}^{?}),
\end{equation}

\begin{equation}\label{Eq:KGUpdate}
    G_{t+1} = G_t \oplus T_t^{+}
\end{equation}

The complete SWM transition is defined by the equation~\ref{Eq:SWMTransition}, which defines a closed-loop neuro-symbolic system in which neural perception and reasoning continuously update grounded scientific memory, while grounded memory constrains and stabilizes neural generation.
\begin{equation} \label{Eq:SWMTransition}
    S_{t+1} = (G_{t+1}, Z_{t+1}, O, C),
\end{equation}

\textit{Scientific Contributions as Modular Updates}
Under this formulation, a scientific paper is interpreted as a modular epistemic update by the equation~\ref{Eq:ScienContribUpdate} and scientific world model evolution is presented by the equation~\ref{Eq:ScienContribUpdate}, so that scholarly communication is no longer modeled as a collection of static documents, but as a dynamic world state updated through structured, auditable contributions.
\begin{equation}\label{Eq:ScienContribUpdate}
    \Delta_t = {Validate}(\Pi_{\psi}(a_t), O, C),
\end{equation}

\begin{equation}
    G_{t+1} = G_t \oplus \Delta_t.
\end{equation}

\textit{Scientific Lineage and Transformation Graphs}
Beyond claim-level knowledge, SWMs must represent the lineage and transformation processes underlying scientific artifacts (e.g., model training, dataset creation, benchmark evaluation).
We define a lineage graph by the equation~\ref{Eq:ClaimLineage}, in which each node $v \in V_t^{\ell}$ represents a scholarly artifact at a specific version or timestamp, and each directed edge $(u,v) \in E_t^{\ell}$ denotes a transformation event (e.g., fine-tuning, dataset filtering, experimental reconfiguration). Each transformation edge can be annotated with a provenance record $p^{\ell}: E_t^{\ell} \rightarrow 2^{P \times U}$ capturing training parameters, compute budget, evaluation context, licensing constraints, and other metadata. This representation enables tracing scientific evolution, propagating inherited properties, and performing forensic analysis of scientific knowledge production.
\begin{equation}\label{Eq:ClaimLineage}
    \mathcal{L}_t = (V_t^{\ell}, E_t^{\ell}),
\end{equation}

\section{Illustrative Example: Food Composition as a Scientific World Model}
Food composition data is a foundational resource for nutrition science, enabling dietary assessment, micronutrient deficiency monitoring, food substitution planning, and public health policy design~\cite{JiomekongFoodInfoEnginee2023, ponka2016CamFoodnutrient, MaldonadoMangoCompo2019, khalis2020MoroccanFCT, fao2019wafct, ElAti2007TunisianFCT}. 

However, food composition resources remain highly uneven across regions. In many African countries, for example, fine-grained nutrient composition data is unavailable in standardized databases. Instead, it is often buried in heterogeneous sources such as scientific papers, FAO technical reports, and spreadsheets. This produces a structural bottleneck: relevant nutritional knowledge exists, but is not machine-actionable, difficult to verify, and costly to consolidate. This gap has direct implications for AI-based nutrition systems. While LLMs can generate plausible descriptions of African foods, they typically fail to provide reliable quantitative nutrient profiles, lack provenance, and often hallucinate values or references. Fig.~\ref{Fig:LLMsHallucination} in Appendix~\ref{Appendix:caseStudy} shows that, for the same African food, Gemini, ChatGPT, and DeepSeek produce divergent nutrient composition estimates, in contrast to Western foods, where responses tend to be more stable. 

In this case study, food composition is used to illustrate how Scientific World Models (SWMs) can transform latent, fragmented nutritional evidence into an explicit, auditable, and queryable WM of a domain. In this setting, the SWM enables downstream tasks such as predicting nutrients from food names and generating hypotheses for food science studies. The following paragraphs present the layered SWM instantiation, and Fig.~\ref{fig:SWMFoodCompArchitecture} in Appendix~\ref{Appendix:caseStudy} shows the architecture.

\textit{Perception / Encoding Layer}
The perception layer allows us to automatically ingest unstructured scholarly artifacts (PDFs, FAO reports, and spreadsheets) and convert them into structured scientific observations. It performs document parsing, table interpretation, entity extraction, and identification of food items, nutrients, and reported quantitative values.

This layer is instantiated using LLM-based information extraction pipelines. The extraction leverages the Open Research Knowledge Graph (ORKG)~\cite{auer2020improving, auer2025ORKGNesy, jiomekongORKG2024, jiomekongLinkedOpenLitReview2024} as a structured target representation for capturing scientific knowledge beyond narrative text. Actually, the ORKG is an open research infrastructure designed to represent scholarly knowledge in a machine-actionable form by modeling papers as structured research contributions rather than static documents. 

\textit{Long-Term Memory Layer}
In this work, the ORKG serves as the long-term memory and enables the organization of scientific key insights into comparable contribution graphs by explicitly encoding key elements such as the research problem, methods, datasets, evaluation metrics, results, etc., extracted by the perception layer. This is achieved through ORKG templates, which specify admissible food information and serve as an epistemic schema that constrains extraction and enforces consistent, comparable scientific contributions. An example of a template, contribution, and comparison table is provided as supplementary material.

\textit{Working / Latent Memory Layer}
The latent memory layer uses the grounded knowledge stored in the ORKG to support the following tasks:
\begin{itemize}
    \item \textit{Infer missing nutrient estimates using analogical reasoning across similar foods:} It should be noted that borrowing food composition values from existing FCT is a common practice in nutrition research~\cite{ponka2016CamFoodnutrient, khalis2020MoroccanFCT, fao2019wafct}. For instance, the Moroccan FCT~\cite{khalis2020MoroccanFCT} has incorporated nutrient values borrowed from the Tunisian FCT~\cite{ElAti2007TunisianFCT}. However, this process is typically performed manually, limiting scalability. Within an SWM, such a transfer can be formalized as an explicit, provenance-aware inference step, enabling automated suggestion of candidate composition values while supporting subsequent expert validation.
        
    \item \textit{Propose food substitution under nutritional constraints:} in case of allergy, for instance, the SWM identifies nutritionally and functionally similar food items by querying the long-term memory and reasoning over shared composition profiles, enabling the generation of alternative ingredients that preserve key nutrients while respecting the specified dietary constraints.
        
    \item \textit{Generate structured hypotheses for future food science studies:} for instance, by querying gaps and structural regularities in the latent-memory, the SWM can propose testable research hypotheses such as ``tropical fruits with similar carotenoid profiles (e.g., mango~\cite{MaldonadoMangoCompo2019}, papaya~\cite{RiveraPapaya2010}) exhibit comparable antioxidant efficacy under equivalent ripening conditions, but diverge significantly under post-harvest storage stress'', thereby transforming latent correlations into explicit, experimentally verifiable scientific questions.

    \item \textit{Generate food composition tables for a specific region:} note that FCTs for many African countries remain incomplete or entirely absent online. However, in practice, constructing a new FCT often involves borrowing, harmonizing, and adapting nutrient values from existing national or regional databases. Within this setting, such a process is typically manual, heterogeneous, and difficult to reproduce, relying on expert-driven reconciliation across incompatible sources. With the proposed SWM, this procedure can be formalized as a structured, ontology-constrained inference-and-alignment problem over a unified food KG.
    \end{itemize}

\section{Alternative Views}
Recent advances in AI-for-science and scholarly understanding have largely been driven by a set of complementary paradigms, each addressing aspects of scientific knowledge processing without explicitly modeling it as a structured, evolving epistemic system. Generic LLMs such as GPT, Gemini, and Claude family models constitute the dominant paradigm in AI-for-Science. However, they primarily operate over unstructured token sequences, and scientific knowledge is implicitly encoded in parameters rather than explicitly represented, limiting interpretability, provenance tracking, and verifiable reasoning.

While RAG improves factual consistency and reduces hallucination, it remains fundamentally document-centric, treating retrieved sources as flat context rather than structured, interlinked scientific claims. As a result, it does not explicitly model contradictions or causal structure across sources.

To improve factual grounding and enable structured reasoning, KAG approaches integrate structured resources such as KGs into LLM workflows. However, in current formulations, knowledge structures are used as auxiliary retrieval or lookup mechanisms rather than as a persistent, evolving epistemic memory with formal update semantics and constraint enforcement.

The Semantic Web has developed rich frameworks for modeling scientific entities, relations, and ontological constraints. While these systems provide strong guarantees of structure and interpretability, they are often labor-intensive to construct and maintain, and struggle to capture the open-ended, uncertain, and evolving nature of scientific discourse at scale.

Emerging systems for automated peer review, paper writing assistance, and literature analysis demonstrate growing utility in augmenting human scientific activity. However, these systems typically combine LLMs with shallow retrieval or rule-based heuristics, without a unified representation of scientific knowledge that integrates latent reasoning with explicit epistemic structure.

\section{Open Challenges}
SWMs introduce a structured alternative to document-centric scientific communication. However, several fundamental challenges remain across the perception, working memory, and long-term memory layers, as well as in their adoption within the scientific ecosystem.

\textit{Perception Layer.}
Given that each research domain is characterized by its own terminology, methodological conventions, and implicit epistemic assumptions, a key challenge for the perception layer is reliably extracting fine-grained scientific semantics from heterogeneous and often incomplete scientific artifacts. Therefore, ensuring robustness across heterogeneous disciplines, reporting standards, and publication styles remains an open problem.

A more fundamental challenge of the perception layer lies in recovering latent scientific context systematically absent from finalized publications, including implicit experimental rationale, intermediate observations, and negative results, contained in researchers' notes, lab logs, and auxiliary materials. Capturing such information is essential to moving beyond polished narrative artifacts toward a more faithful and causally complete representation of the scientific process, yet it remains largely unaddressed by current document-centric extraction and representation approaches.

\textit{Working memory.}
LLMs used as working memory in neuro-symbolic and RAG systems have been shown to exhibit hallucinations, poor calibration, and limited robustness in multi-step reasoning tasks, particularly under distribution shift or incomplete grounding. Hallucinations remain a widely documented limitation of LLMs even in recent frontier models~\cite{ALANSARI2026100970}. In addition, studies on reasoning failures highlight persistent difficulties in causal reasoning, long-horizon inference, and consistent multi-step logical composition~\cite{song2026LLMsReasoning}.

RAG and KAG~\cite{LiangKAG2025} systems partially mitigate these issues by grounding outputs in external knowledge sources. However, they do not eliminate hallucinations~\cite{BarnettRAGFailure2024}. Recent research shows that RAG systems can still produce unfaithful or unsupported statements due to failures in retrieval, misalignment between retrieved context and generation, or synthesis errors in the decoder state~\cite{BarnettRAGFailure2024}. More broadly, hallucination persists as a system-level phenomenon arising from interactions among retrieval, representation, and generation components rather than a single-module failure. A central challenge, therefore, is to design working memory modules that remain faithful to grounded evidence while preserving the flexibility needed for AI-for-science tasks.

\textit{Long-Term Memory Layer.}
Constructing and maintaining scholarly ontologies and KGs, which in this work constitute the long-term memory layer, remains an open problem. A further fundamental limitation is the systematic absence of latent scientific context in finalized publications. The perception layer aims to partially mitigate these challenges. However, this introduces additional challenges related to data accessibility, licensing constraints, and institutional adoption. A significant portion of scientific literature remains behind paywalls or governed by restrictive licenses, limiting large-scale ingestion into WMs. Moreover, achieving meaningful adoption requires convincing publishers, conferences, and research communities to support machine-readable scientific representations and to integrate tools for exporting structured scientific knowledge into WMs as a complementary artifact to traditional PDFs.

\textit{Evaluation}
Given that SWMs represent a shift from document-centric representations of science to stateful, structured, and continuously updated epistemic models of scientific knowledge, a corresponding paradigm shift in evaluation is required. In particular, current peer review systems and AI-based tools should evolve from primarily narrative and document-centric assessment toward structured, evidence-aware, and machine-verifiable evaluation processes. In this setting, new evaluation metrics must move beyond surface-level linguistic metrics to assess claim correctness, detect contradictions, assess the reproducibility of inferred conclusions, and evaluate the stability and consistency of knowledge under iterative updates and potentially conflicting evidence across studies. 

\textit{Adoption barriers.}
Beyond technical challenges, a key open question is: How can such structured world models be adopted within existing scientific publishing ecosystems?'' Actually, journals and conferences are currently optimized for narrative PDF-based communication, and transitioning to SWMs requires changes to submission formats, peer-review workflows, and validation standards. This raises a socio-technical challenge: designing SWMs that are not only technically feasible, but also compatible with institutional scientific practices and incentives, or gradually integrable into existing workflows.

\section{Conclusion and Take Away Message}
This position paper argued that current AI-for-science systems remain fundamentally constrained by document-centric representation of scientific knowledge, which obscures the underlying epistemic structure of science. To address this limitation, we introduced SWMs, a neuro-symbolic framework that organizes scientific knowledge into three interacting layers: perception, working memory, and long-term memory, enabling a unified view of scientific communication as a continuously evolving, structured, and verifiable world state. Beyond architecture, SWMs motivate a shift in how scientific knowledge is represented, updated, and evaluated, moving from static narratives toward dynamic, claim-centric, and provenance-aware models of science. This reframing highlights both technical and institutional challenges, including robust knowledge extraction, neuro-symbolic alignment, and the redesign of evaluation and peer review mechanisms to support epistemically grounded assessment.


\newpage

\section*{AI Usage Description}
Generative AI was used only for language editing, restructuring, and improving the manuscript's clarity. No AI-generated content was used to create or modify scientific claims.

\bibliographystyle{unsrt}
\bibliography{paper}

\newpage
\appendix
\section{Guiding Principles for Constructing Unified SWMs}
\label{Appendix:SWMsGuidingPrinciples}
We propose the following guiding principles for constructing unified SWMs that integrate latent (neural) and grounded (symbolic) representations of scientific knowledge.

\textit{Bidirectional grounding.} 
SWMs must support bidirectional interaction between latent and grounded representations. Neural components (e.g., LLMs) extract structured scientific knowledge from unstructured artifacts, while symbolic structures provide constraints and evidence-grounded context to guide reasoning and generation.
To address hallucination, unverifiable generation, and the inability of purely latent systems to maintain epistemic consistency, SWMs must support two-way interaction between neural and symbolic representations.
\begin{itemize}
    \item Latent-to-grounded: extraction of structured claims, entities, and relations from text;
    \item Grounded-to-latent: retrieval and constraint-based conditioning of neural reasoning and generation.
\end{itemize}

\textbf{Ontology-constrained explicitness.}
To enable schema validation, structured comparison across papers, and explicit representation of assumptions, scientific knowledge should be encoded under explicit schemas that define admissible entities, relation types, and claim structures. Ontologies provide the normative layer that distinguishes meaningful scientific claims from plausible but invalid statements.

Scientific knowledge must be encoded under an explicit ontological schema defining valid entity types, relations, and claim structures. This ensures semantic consistency, enables structured comparison across studies, and prevents unconstrained generation of scientifically invalid statements.

\textbf{Provenance and auditability by design.}
For reproducibility, scientific accountability, and machine-actionable peer-review, all extracted or generated scientific claims must be traceable to evidence.

Every scientific claim in the SWM must be traceable to its origin (e.g., text span, dataset, figure, experiment, or code). Provenance is treated as a first-class component, enabling reproducibility, auditability, and trustworthy machine-assisted reasoning.

\textbf{Modular and incremental knowledge updates.}
Scientific contributions should be modeled as modular updates to the SWM state (i.e., explicit deltas), enabling conflict resolution, incremental refinement, versioning of claims and evidence, and systematic tracking of scientific evolution.

Scientific contributions are modeled as explicit, modular updates to the global WM rather than isolated documents. This supports continuous refinement, versioning of knowledge, and explicit tracking of contradictions and corrections over time.

\textbf{Epistemic consistency checking.}
To support peer review, plagiarism detection, hallucination detection, and epistemic forensics, SWMs must enable automated consistency checks across scientific contributions, including contradiction detection, assumption-mismatch identification, citation-claim alignment verification, and discovery of incomplete causal structures. Therefore, SWMs transform peer review from a subjective, document-centric process into a structured, machine-assisted epistemic evaluation, reducing the risk of the silent propagation of invalid or unverified scientific claims.

Epistemic consistency and cross-paper reasoning. SWMs must support automated reasoning over the global scientific state, including detecting contradictions, identifying assumption mismatches, and checking consistency across publications. This shifts peer review from document-level judgment to system-level validation.

\section{Applications of Scientific World Models}
\label{Appendix:SWMsApplications}
Scientific literature can be viewed as a partially observed dynamical system. Each publication provides a noisy observation of an underlying scientific state, scientific methods act as interventions, and reported results constitute evidence-constrained updates to communal knowledge. Under this perspective, papers are not merely narrative artifacts but \textit{state transitions} in a shared epistemic environment. Consequently, an SWM that combines latent representation learning with grounded symbolic structure enables a new class of scholarly tools that operate on scientific knowledge as an evolving, queryable, and auditable world state. We outline key application domains enabled by SWMs in the following paragraphs.

\textit{Scientific authoring and paper writing assistance.} SWMs enable evidence-grounded scientific writing by coupling LLM generation with structured long-term memory and epistemic constraints. In particular, SWM-based authoring systems can: (a) Generate structured related work sections by retrieving semantically and causally relevant contributions organized into comparison tables (e.g., the ORKG-style comparison tables~\cite{}) rather than relying on surface-level citation similarity or embedding proximity; (b) Recommended missing citations and identify closest baselines through graph-based novelty and dependency analysis; (c) Produce claim-evidence aligned writing by linking generated statements to explicit provenance (tables, experiments, prior claims); (d) Detect potential contradictions between new claims and previously reported results stored in the grounded memory.

\textit{Scholarly knowledge extraction and structured contribution modeling.}
A central utility of SWMs lies in transforming unstructured scholarly artifacts into machine-actionable representations. This enables: (a) Automatic extraction of research contributions, including tasks, datasets, methods, metrics, and experimental results; (b) Structured capture of experimental setups (hyperparameters, ablations, evaluation protocols) and normalization into comparable forms.

\textit{Machine-assisted peer review and epistemic validation.}
Current peer review infrastructure and assistance tools, such as Google's Paper Assistant Tool (PAT)~\footnote{\url{https://blog.neurips.cc/2026/04/21/neurips-supports-authors-with-googles-paper-assistant-tool-pat/}}, Pangram\footnote{\url{https://www.pangram.com/}} primarily rely on latent world model (LLM embeddings and text-based reasoning) operating over PDF narratives. As a result, they can generate fluent feedback and surface-level critiques, but they do not explicitly model claim structure, causal dependencies, or cross-paper consistency, and therefore cannot support rigorous verification, contradiction-aware reasoning, or auditable scientific assessment.

By making scientific claims explicit and linking them to evidence, SWMs support semi-automated peer review workflows that move beyond document-centric evaluation. For instance, SWM-based review assistants can: (a) Detect missing or misrepresented related work through structured similarity and claim overlap analysis; (b) Flag novelty conflicts by identifying prior occurrences of equivalent contributions under different terminology; (c) Detect contradictions across papers by reasoning over claim graphs and evaluation contexts; (d) Identify unsupported claims by checking whether evidence links and experimental validation are present; (e) Verify methodological completeness by detecting missing hyperparameters, absent baselines, or inconsistent ablation reporting.

\textit{Idea generation and scientific brainstorming.}
Beyond extraction and validation, SWMs enable generative scientific exploration by exposing structural gaps in the modeled knowledge space. This includes: (a) Identifying unexplored combinations of tasks, datasets, methods, and evaluation protocols through graph-based incompleteness analysis; (b) Detecting ``holes'' in the KG that correspond to missing experiments, missing comparisons, or untested assumptions; (c) Proposing research questions and hypotheses by leveraging latent semantic generalization constrained by grounded epistemic structure.

\textit{Meta-research and Scientific Forensics}
SWMs enable large-scale meta-scientific analysis by explicitly modeling the lineage, propagation, and validation history of scientific claims. This supports: (a) Tracking the propagation of benchmark bias and dataset artifacts across downstream models and papers; (b) Tracing claim lineage (who introduced a claim, who reproduced it, under which conditions, and with what outcomes); (c) Detecting questionable scientific patterns such as over-claiming, metric gaming, selective reporting, and systematic failure to report negative results.

\section{Food Composition as a Scientific World Model}
\label{Appendix:caseStudy}

\begin{figure}
    \centering
    \includegraphics[scale=0.3]{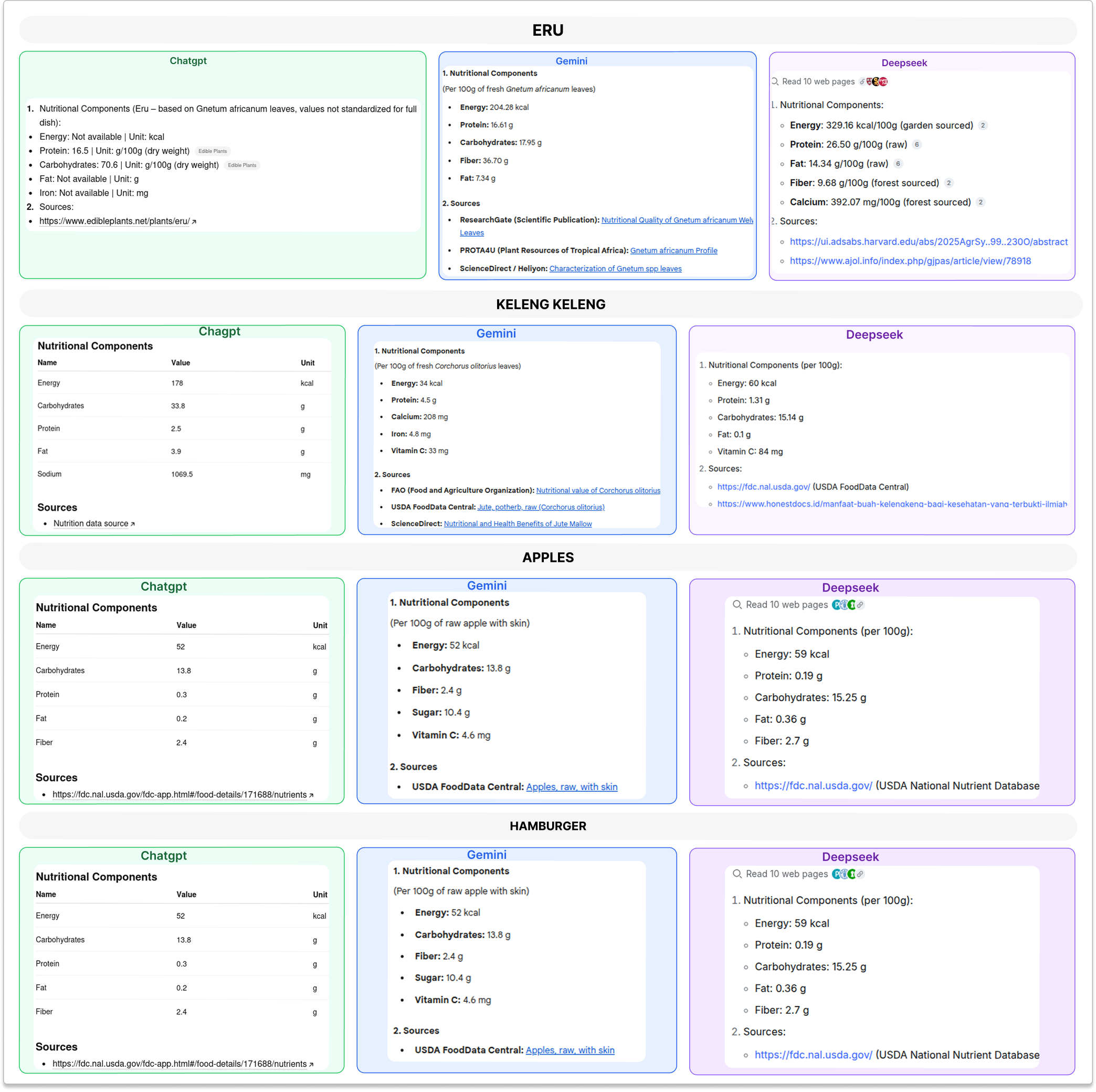}
    \caption{Comparison of LLM-generated nutrient composition estimates for African versus Western foods, highlighting higher variability and inconsistency for African food items.}
    \label{Fig:LLMsHallucination}
\end{figure}

\begin{figure}
    \centering
    \includegraphics[scale=0.35]{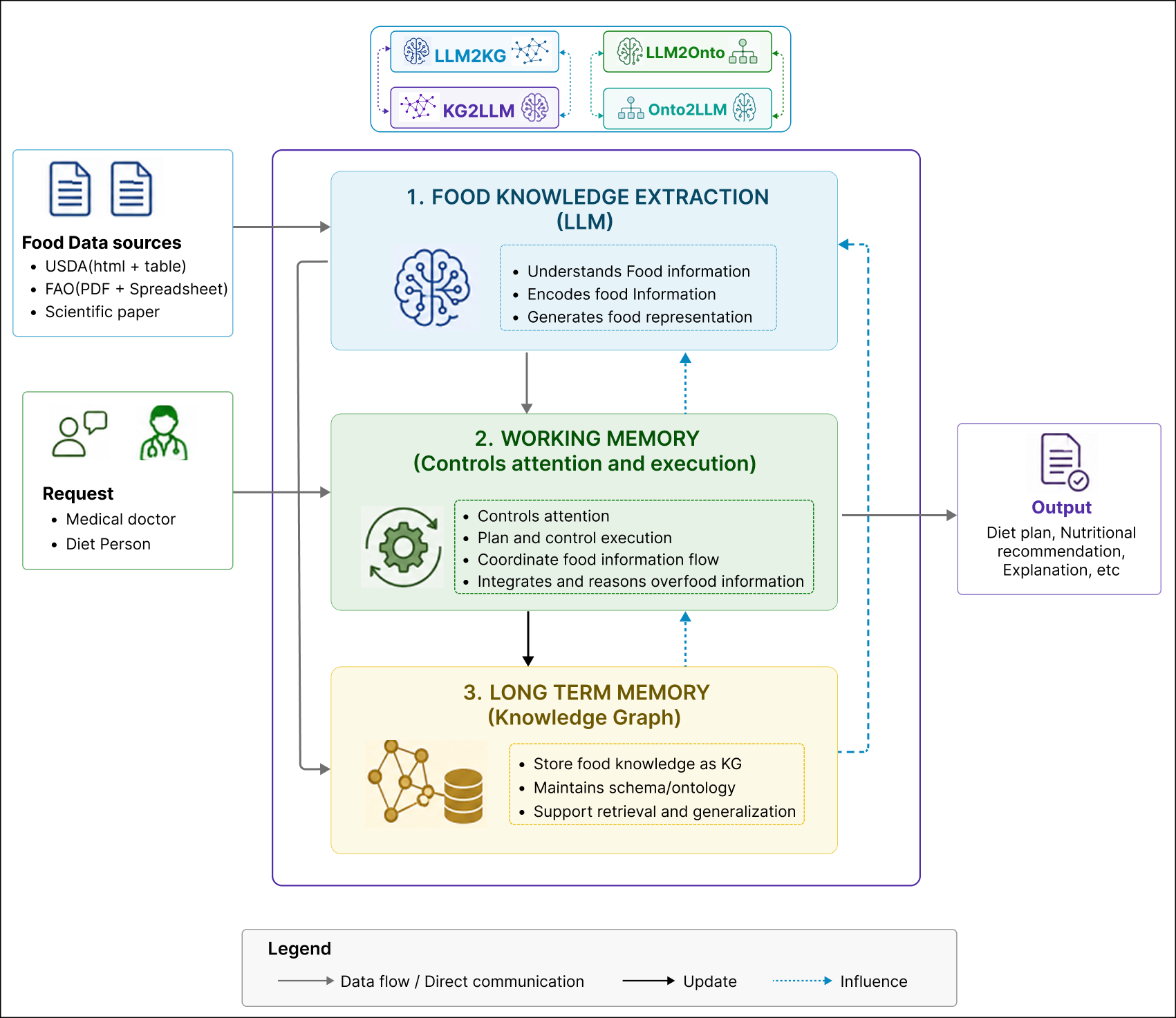}
    \caption{Scientific World Model architecture for food composition modeling and reasoning.}
    \label{fig:SWMFoodCompArchitecture}
\end{figure}




\end{document}